\documentclass[sigconf,nonacm,screen,10pt,balance=false]{acmart}
\usepackage{infplane-preprint}
\usepackage{placeins}
\usepackage{flushend}
\graphicspath{{figs/}}
\title{APRO-MoE: Adaptive Precision Offloading\texorpdfstring{\\}{ }for Efficient SSD-backed MoE Serving}
\newcommand{\paperrunningtitle}{APRO-MoE: Adaptive Precision Offloading for Efficient SSD-backed MoE Serving}
\newcommand{\paperauthors}{Wei Xiong\quad Jie Zhang\quad Zitao Wang\quad Yang Tian\quad Weihang Ouyang\textsuperscript{*}}
\newcommand{\paperemail}[1]{\href{mailto:#1}{\nolinkurl{#1}}}
\newcommand{\affiliations}{Infplane Computing Lab\\[2pt]\paperemail{research@infplane.com}}
\newcommand{\authornotes}{Corresponding author.\\
  -\enspace Weihang Ouyang (\paperemail{weihang.ouyang@infplane.com})\\
  -\enspace Wei Xiong (\paperemail{wei.xiong@infplane.com}; \paperemail{xiongweithu@gmail.com})}
\newcommand{\paperdate}{}
\newcommand{\paperlinks}{}
\newcommand{\abstracttext}{When the expert weights of a mixture-of-experts (MoE) model exceed the combined capacity of CPU and GPU memory, uniformly lowering their precision can degrade model quality, while loading whole experts from SSD on demand can stall inference.
The latter problem is particularly pronounced during prefill and concurrent decoding, when a single forward pass may activate more experts than memory can hold.
We present APRO-MoE, an adaptive precision offloading system for local MoE inference.
Its nested weight representation keeps an executable low-precision base for every expert in memory, so only precision upgrades require SSD reads, and only the missing refinement data are fetched.
We design a policy that uses recent routing history to select experts for higher precision by accumulated gating weight and gives frequently invoked experts within that set priority on the GPU.
Our CPU and GPU kernels operate on the nested representation, increasing parallelism for small batches and reusing reconstructed weights across tokens in larger batches.
On Qwen3.5-122B-A10B and Qwen3.5-397B-A17B, APRO-MoE delivers $10.0$--$20.9\times$ the request-level prefill throughput and $2.1$--$2.6\times$ the single-request decode rate of the fastest evaluated SSD offloading baseline for each metric and setting.
At 16 concurrent requests, its aggregate output throughput reaches $19.75\times$ and $9.86\times$ that of the fastest evaluated baseline on the two models, respectively.
On MMLU and HellaSwag, APRO-MoE's scores are within 0.3 percentage points of the uniform high-precision baseline in our quality evaluation setting.
}
\hypersetup{
  pdftitle={APRO-MoE: Adaptive Precision Offloading for Efficient SSD-backed MoE Serving},
  pdfauthor={Wei Xiong, Jie Zhang, Zitao Wang, Yang Tian, Weihang Ouyang}}

\begin{document}
\maketitle
\enlargethispage{\baselineskip}
\section{Introduction}

Data privacy motivates local deployment of large language models (LLMs) since sensitive inputs can remain on the device~\cite{zheng2025edgellm}.
However, limited computational capacity makes it difficult to run these models efficiently on local hardware.
Many LLMs use a mixture-of-experts (MoE) architecture that limits per-token computation by activating only a few experts from a larger pool.
However, the system still needs access to all expert weights, whose total size can exceed the combined capacity of system memory (DRAM) and graphics memory (VRAM) on a local device.
Even though quantization reduces the memory needed to store expert weights by encoding them with fewer bits, using low precision for all experts can sometimes substantially degrade model quality~\cite{huang2025mixturecompressor}.

In recent years, researchers have developed MoE inference frameworks that offload some expert weights to a solid-state drive (SSD) and load them on demand.
Such SSD offloading allows systems with limited memory to retain higher-precision weights.
Even though SSDs provide cheap storage, their higher read latency and lower bandwidth relative to DRAM and VRAM might result in stalls when expert weights are loaded on demand.
For instance, FlashMoE proposed a learned expert-management policy to reduce SSD reads, yet loading expert weights accounts for over 70\% of its decode time~\cite{kim2026flashmoe}.

Expert management in existing MoE frameworks with SSD offloading focuses primarily on single-request decode.
As each step generates one token and activates only a few experts, the system can keep frequently used expert weights in memory to avoid reading them repeatedly from SSD.
It can also prefetch weights for upcoming layers while the current layer runs, reducing the time spent waiting for SSD reads~\cite{yi2025edgemoe}.
During prefill, however, the model processes multiple prompt tokens simultaneously and may activate more experts per layer than the cache can hold.
Loading the missing weights from SSD can significantly slow prefill.
Similarly, concurrent decode requests compete for cache space, so loading weights for one request can evict weights that another will soon need~\cite{song2024promoe}.
Repeated reads consume SSD bandwidth and can limit throughput gains.
In some cases, concurrency degrades performance, reducing aggregate output throughput below that of a single request (which is also observed in Section~\ref{sec:evaluation}).

\begingroup
In summary, an efficient local inference system must support large MoE language models even when their expert weights exceed the combined capacity of system memory and GPU memory.
Although SSD storage can supplement more expensive memory, the system must adapt SSD-to-memory weight transfers to different expert access patterns.
Given the limited read bandwidth of SSDs, the system must also minimize the amount of weight data it reads.
Finally, high inference throughput requires effective use of the limited computing resources on the local device, including both the CPU and the GPU.

To address these challenges, we present APRO-MoE, a precision-offloading system for local MoE inference.
Our four contributions are as follows:
\begin{enumerate}
    \makeatletter
    \@clubpenalty=10000
    \makeatother
    \widowpenalty=10000
    \item \textbf{Adaptive precision offloading.}
    APRO-MoE keeps a low-precision base for every expert in memory and adapts the set of higher-precision experts as their importance changes during inference.
    Since only precision upgrades require SSD reads, even when prefill or concurrent decoding activates many experts, each can execute from resident weights.

    \item \textbf{Expert precision selection and placement.}
    APRO-MoE uses recent gating weights to estimate expert importance and assigns higher precision to important experts.
    Within this set, it places frequently accessed experts on the GPU and less frequently accessed experts on the CPU to take advantage of both processors.

    \item \textbf{Nested weight representation and efficient expert kernels.}
    Reusing resident Q4 indices reduces the data read per Q4-to-Q8 upgrade by 39.13\% compared with loading a complete Q8 representation.
    Our CPU kernels reconstruct weights inside the dot-product loop, achieving $1.59$--$2.55\times$ speedups over a CPU baseline that adapts a prior method for computing with nested quantized weights.

    \item \textbf{High-throughput local inference.}
    In our evaluation, APRO-MoE efficiently serves models whose weights exceed the combined CPU and GPU memory budget while maintaining model quality close to that of uniform high-precision quantization on MMLU and HellaSwag.
    In single-request experiments, APRO-MoE delivers $10.0$--$20.9\times$ the highest prefill throughput and $2.1$--$2.6\times$ the highest decode rate achieved by the evaluated SSD offloading baselines.
    With 16 concurrent requests, APRO-MoE achieves $19.75\times$ and $9.86\times$ the aggregate output throughput of the fastest evaluated baselines on Qwen3.5-122B-A10B and Qwen3.5-397B-A17B, respectively.
\end{enumerate}
\par
\endgroup

\section{Background and Motivation}

\subsection{Local MoE Inference}

Running large language models (LLMs) locally keeps sensitive inputs on the
device and reduces reliance on cloud services~\cite{lin2024awq}. It can also
lower recurring cloud API costs.

Limited compute and memory resources make large models difficult to run on
local devices. Sparse mixture-of-experts (MoE) models reduce the
computational cost of local inference by activating only a few experts for
each token~\cite{fedus2022switch,jiang2024mixtral}. Consider an MoE layer
with $E$ routed experts. For a token state $h_t$, the router produces a
score vector $s_t\in\mathbb{R}^{E}$ and selects the $k$ highest-scoring
experts. The selected expert set $\mathcal{S}_t$ and the routed-branch
output are
\[
\mathcal{S}_t=\operatorname{TopK}(s_t,k),
\qquad
y_t^{\mathrm{routed}}=\sum_{e\in\mathcal{S}_t}g_{t,e}f_e(h_t),
\]
where $f_e(h_t)$ is the output of expert $e$ for token $t$, and $g_{t,e}$
is the normalized gating weight assigned to that expert.

Even though each token activates only a few experts, the runtime must
retain access to the full set of expert weights for subsequent
tokens~\cite{xue2024moe}, and their total size can exceed the combined
capacity of DRAM and VRAM. However, this sparsity also allows the runtime
to use cheap SSD storage to supplement local memory. For instance, prior
work has explored keeping frequently accessed experts in memory and loading
colder experts from SSD as needed~\cite{kim2026flashmoe,yi2025edgemoe}.
Nevertheless, the effectiveness of these approaches depends on the resident
expert set, whose coverage of the active experts can vary substantially
across inference modes.

For a forward pass with $T$ tokens, the number of tokens $T_e$ routed to
expert $e$ satisfies
\[
T_e=\sum_{t=1}^{T}\mathbf{1}\!\left[e\in\mathcal{S}_t\right],
\qquad
\sum_{e=1}^{E}T_e=kT.
\]

During single-request decode, each forward pass activates $k$ experts per
MoE layer, and each selected expert processes one token. During prefill or
multi-request decode, a forward pass processes multiple tokens. Together,
these tokens can activate far more than $k$ distinct experts in the same
layer, and individual experts may process multiple
tokens~\cite{kamahori2025fiddler,zhong2024distserve}.

The resident weights may therefore cover all $k$ experts needed for a
single-request decode step but only part of the larger set needed for a
multi-token pass. With whole-expert offloading, each miss requires reading
the full expert-weight representation from SSD. Loading one expert may
also evict another that will soon be needed, leading to repeated
reads~\cite{kim2026flashmoe}. Given the limited bandwidth of SSDs, these
reads can stall computation. To reduce such stalls, the runtime must
account for expert access patterns across workloads when deciding which
model data to keep in memory and which to load from SSD on demand
(Section~\ref{sec:expert-weight-residency}).

For expert weights that must be fetched from SSD, the weight
representation determines how much data the runtime reads. Weight
quantization uses fewer bits per weight than the original format, allowing
more experts to remain in memory and reducing the amount of data read
from SSD when loading an expert~\cite{squeezellm2024,lin2024awq}. However,
using the same low precision for all experts can degrade model quality. To
alleviate this quality loss under a fixed memory budget, the runtime can
reserve higher precision for experts that contribute more to model
outputs. Such an allocation may change during inference, and the runtime
therefore must also consider how to minimize the amount of data read from
SSD when switching experts between precision levels
(Section~\ref{sec:expert-precision-quality}).

Once the weights are ready for execution, local systems can use both the
CPU and GPU to improve inference performance~\cite{ktransformers2025,hybrimoe2025}.
In our single-expert microbenchmark, we processed one token with Q8
weights initially in DRAM. The median latency was 98\,$\mu$s for direct
CPU execution and 211\,$\mu$s for transferring the weights to the GPU and
executing the expert there. For an expert processing few tokens, direct
CPU execution can thus reduce latency by
avoiding the transfer of its weights from DRAM to the GPU~\cite{kamahori2025fiddler}.
Moreover, experts in the same layer can differ in both precision and
token count, and the runtime can combine their outputs only after both
devices finish their assigned tasks~\cite{hybrimoe2025}. To make efficient
use of limited local compute resources, the runtime must therefore
account for these differences when selecting kernels and scheduling
expert tasks across the CPU and GPU (Section~\ref{sec:quantized-expert-execution}).

\subsection{Expert Weight Residency and Loading \texorpdfstring{\mbox{under}}{under} Limited Memory}
\label{sec:expert-weight-residency}

An MoE runtime must retain access to the full set of expert weights, although
each forward pass during single-request decode processes only one new token
and activates only a few experts per layer. For Qwen3.5-122B, the 256
routed experts in one MoE layer occupy 4.83~GB in BF16, but each token
accesses only eight of them, corresponding to 151.0~MB of
weights~\cite{qwen35122card2026}. Existing studies show that adjacent tokens
can reuse the same experts, with some experts selected repeatedly across
decode steps and others rarely accessed~\cite{eliseev2023offloading,xue2024moe}.
Systems can exploit this locality to reduce memory pressure by keeping
frequently used expert weights in memory and offloading colder experts to
SSD, fetching their weights on demand~\cite{kim2026flashmoe,yi2025edgemoe}.

During single-request decode, each MoE layer activates only a few experts
for the current token. When a forward pass processes multiple tokens
(e.g., during prefill or multi-request decode), those tokens may collectively
activate more experts per layer than can be kept in memory~\cite{song2024promoe}.
If the runtime offloads whole experts, computation can then stall while it
fetches a missing expert's weights from SSD. Loading that expert may also
evict another that will soon be needed, causing repeated
reads~\cite{kim2026flashmoe}. To reduce repeated SSD reads, we propose
keeping all experts resident in memory, with higher precision for experts
that contribute more to model outputs and lower precision for the rest.
Thus, even a previously cold expert can be executed directly from its
resident weights. Accordingly, the runtime must estimate which experts are
likely to be reused and decide which to prioritize for higher precision.

Access history provides a basis for these decisions. Least recently used
(LRU) and least frequently used (LFU) policies estimate reuse through access
recency and frequency, respectively~\cite{megiddo2003arc}. Mixtral-Offloading uses LRU for expert
caching, while FlashMoE combines recency and frequency in a learned
replacement policy to reduce repeated
loading~\cite{eliseev2023offloading,kim2026flashmoe}. These approaches
improve weight reuse. However, LRU and LFU are general cache-replacement
algorithms that prioritize access patterns without explicitly considering
how the cached data contribute to model outputs. In an MoE layer, the
router assigns a gating weight to each router-selected expert, and the layer
sums their weighted outputs. These weights vary across experts and
inputs, so experts invoked equally often can accumulate different gating
weights. Access recency and frequency do not capture this difference in
output weighting; gating weights provide an additional signal of expert
importance.

We therefore distinguish which experts receive limited higher-precision
capacity from where their prepared higher-precision representations are
placed. Accumulated gating weights guide higher-precision allocation. Once
that set is determined, selection frequency guides its placement between CPU
DRAM and GPU memory.
Experts with similar accumulated gating weights can process different
numbers of tokens. For workloads that benefit from GPU execution, more
frequent access offers more opportunities for acceleration. Expert
importance thus guides precision allocation, while selection frequency guides device
placement. The size of weight representations further determines how much
data can remain resident and the volume of weight transfers. The
next subsection examines the relationship among expert precision, model
quality, and refinement I/O.

\subsection{\texorpdfstring{\raggedright Expert Precision and Incremental
\mbox{Refinement}}{Expert Precision and Incremental Refinement}}
\label{sec:expert-precision-quality}

Uniform low-bit quantization reduces the memory required to store model
weights and the volume of weight transfers, but it can also degrade model
quality. For example, uniform 4-bit round-to-nearest (RTN) quantization
reduces Qwen-MoE-14B's average accuracy across seven tasks from a
floating-point baseline of 51.20\% to 36.89\%~\cite{chen2025moequant}.

To limit this quality loss under a fixed memory budget, we reserve higher
precision for experts that contribute more to model outputs and keep the
rest resident at lower precision, as described in
Section~\ref{sec:expert-weight-residency}. For the same layer input and
routing result, let $\delta_{t,e}$ be the difference between expert $e$'s
outputs for token $t$ at its selected precision and at a reference
precision, and let $g_{t,e}$ be its normalized gating weight. For the
selected expert set $\mathcal{S}_t$, the routed-branch output error is
\[
\Delta y_t^{\mathrm{routed}}
=
\sum_{e\in\mathcal{S}_t}g_{t,e}\,\delta_{t,e}.
\]

When two experts have output errors of equal magnitude, the expert with the
larger gating weight contributes a larger error term to the sum. We therefore
use accumulated gating weights as a low-cost proxy for expert importance
when allocating higher precision.

As inputs change, the runtime may need to adjust the higher-precision
expert set and fetch weight data from SSD to upgrade individual experts.
If the system stores a full copy of an expert's weights at each precision,
an upgrade may require reading the entire higher-precision copy. Frequent
adjustments can therefore increase demand for SSD bandwidth. To reduce this
traffic, we combine importance-based precision allocation with nested
quantization codes~\cite{park2024any}. Each expert has an executable
low-precision base and a refinement package that the runtime can fetch
separately from SSD. Each low-precision index is a prefix of its
higher-precision counterpart, so the runtime can construct the
higher-precision representation by reusing the resident indices and
fetching only the missing index bits, target-precision codebooks, and
associated metadata. Experts removed from the set resume execution from
their low-precision bases. Thus, when the set changes, the runtime reads
from SSD only the missing refinement data for upgraded experts. Compared
with loading complete higher-precision weights, incremental refinement
significantly reduces the volume of SSD I/O during precision changes.

Once experts are ready to execute at their assigned precisions, their
execution latency depends on the number of tokens assigned to each expert,
the weight format, and the execution device. The next subsection examines
how these factors affect execution efficiency on the CPU and GPU.

\subsection{Execution Costs of Quantized Experts}
\label{sec:quantized-expert-execution}

A lower bit width reduces the memory footprint of resident expert weights,
but it does not guarantee lower execution latency. We measured a single
expert from Qwen3.5-122B using the CPU backend of ggml, the tensor
library on which llama.cpp is built~\cite{llamacpp2026,ggml2026}. With the
weights resident in CPU memory and 128 tokens assigned to the expert, median
execution latency was 1.08~ms for Q4 and 0.96~ms for Q8. Whether a lower bit
width speeds up execution therefore depends on how the format-specific
kernel processes the weights and on the expert workload.

The weight format determines how the kernel obtains the weight values used
in multiply-accumulate operations, while the per-expert token count,
\(T_e\), determines how the cost of weight preparation can be amortized.
For codebook-quantized weights, the kernel uses low-bit indices to look up
the corresponding weight values~\cite{park2024any}. For small per-expert
batches, fusing codebook lookup with multiply-accumulate operations avoids
materializing a full dequantized weight matrix and the associated memory
traffic~\cite{guo2024flute}. For larger batches, if sufficient temporary
memory is available, the kernel can materialize the weights once and reuse
them across token rows in a matrix multiplication. Within a single forward
pass, the number of tokens routed to each expert can vary widely. Even
when each expert uses a kernel suited to its workload, expert tasks can
therefore take different amounts of time to complete.

\begingroup
\clubpenalty=10000
When these tasks run across the CPU and GPU, the later of the two
completion times determines when the runtime can merge their outputs. For
example, KTransformers executes shared experts on the GPU while the CPU
processes routed experts. If the GPU finishes first, the runtime waits for
the remaining CPU tasks before merging the outputs~\cite{ktransformers2025}.
HybriMoE incorporates this constraint into its intra-layer scheduling
objective by minimizing the larger of the estimated CPU and GPU completion
times~\cite{hybrimoe2025}. Thus, once expert precision and device placement
are fixed, the runtime still needs to partition and schedule expert tasks
on each device according to their workloads to reduce waiting before the
output merge.
\par\endgroup

\section{System Design of APRO-MoE}

\subsection{System Overview}
\label{sec:system-overview}

\begin{figure*}[!t]
  \centering
  \includegraphics[width=\textwidth]{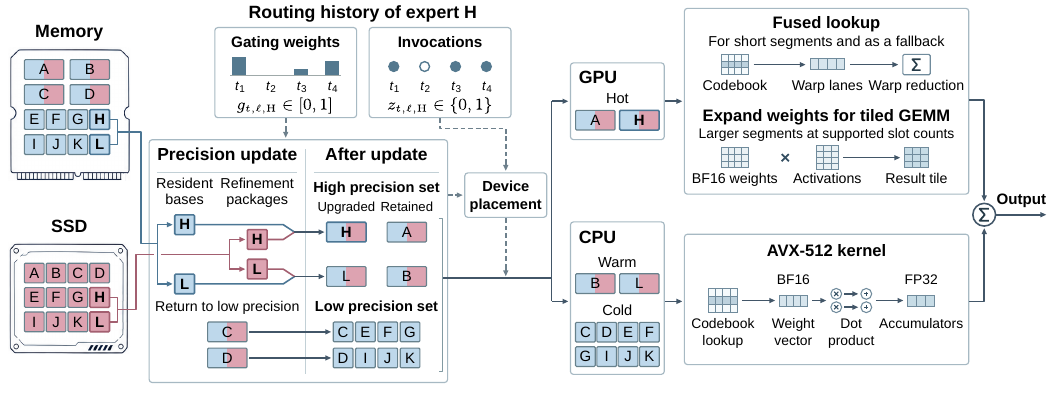}
  \caption{\textbf{Overview of APRO-MoE.}
  Gate-mass share guides precision selection, and invocation share guides GPU/CPU
  placement within the high-precision expert set. In the example shown, the runtime
  upgrades experts H and L by combining their resident low-precision bases
  (blue) with refinement packages read from the SSD (red).
  The CPU reuses reconstructed weight vectors across tokens to avoid repeated codebook lookups.
  The GPU fuses lookup with computation for short token segments and uses tiled GEMM when
  longer segments can amortize the cost of weight expansion.}
  \label{fig:system-overview}
\end{figure*}

We present APRO-MoE (Figure~\ref{fig:system-overview}), an inference system for efficiently deploying large MoE
models on local devices with limited memory and compute capacity. APRO-MoE keeps
a complete set of low-precision weights for every routed expert in memory. For
some important experts, it also retains higher-precision weights in memory to
alleviate the loss in output quality caused by quantization. With all experts
resident in memory, the runtime avoids stalls caused by frequently loading
experts from the SSD, enabling high throughput across workloads including
single-/multi-request decoding and prefilling.

As the relative importance of experts changes during inference, APRO-MoE updates
its set of higher-precision experts. To reduce I/O during these updates, we
propose a precision offloading technique that stores the refinement data for
each expert on the SSD. We adopt a nested weight representation in which each
low-precision index is a prefix of the corresponding higher-precision index. To
construct the higher-precision representation of an expert, the runtime reuses
the low-precision part already in memory and reads only the high-precision
refinement data from the SSD (Section~\ref{sec:expert-representation}).

APRO-MoE uses recent routing history to dynamically determine which experts to
keep at higher precision and how to place those experts across the CPU and GPU
(Sections~\ref{sec:demand-estimation} and~\ref{sec:precision-updates}). Since
an MoE layer combines expert outputs using the router's gating weights, the
runtime uses the gating weight each expert accumulates over recent tokens to
determine which experts have priority for higher precision. Within the
high-precision expert set, more frequently invoked experts have priority for GPU
execution (Hot), and the remaining experts run on the CPU (Warm). Experts
outside this set run on the CPU using their resident low-precision weights
(Cold).

The CPU and GPU can execute their assigned experts in parallel using quantized
kernels tailored to the weight format and the number of tokens being processed
on each device (Section~\ref{sec:expert-execution}). Once both devices finish,
the runtime merges their outputs weighted by the router's gating weights.

\subsection{Nested Weight Representation}
\label{sec:expert-representation}

APRO-MoE keeps a low-precision version of every routed expert in memory.
As the relative importance of experts changes during inference, the runtime
updates its set of higher-precision experts. With independent encodings,
upgrading an expert would require reading its complete higher-precision
representation from the SSD. APRO-MoE adopts a nested weight
representation~\cite{park2024any} so that each upgrade reuses the resident
low-precision indices and reads only the refinement data from the SSD. We
refer to this combination of a resident low-precision base and on-demand
refinement as \emph{precision offloading} in our work.

\begin{figure}[!ht]
  \centering
  \includegraphics[width=\columnwidth]{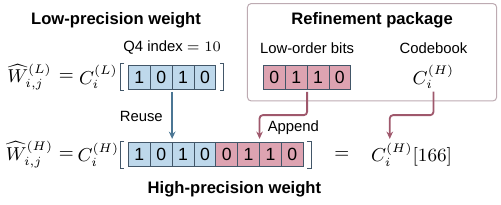}
  \caption{\textbf{Nested weight representation for a Q4-to-Q8 upgrade.}
  In a projection matrix of a selected expert, $W_{i,j}$ denotes the weight in
  row $i$ and column $j$. Its low-precision codebook index is 10, written in
  binary as \texttt{1010} (blue). The refinement package supplies four
  low-order bits \texttt{0110} (red) and the high-precision codebook.
  Appending \texttt{0110} to \texttt{1010} gives \texttt{10100110}, the
  binary encoding of index 166 in that codebook.}
  \label{fig:nested-weight-representation}
\end{figure}

Within each projection matrix of a routed expert, each output row has its own
low-precision ($L$) and higher-precision ($H$) codebooks. For a weight in
output row $i$ and input column $j$, the $b_\pi$-bit index $q_{i,j}^{(\pi)}$
selects one of the $2^{b_\pi}$ entries in the corresponding codebook
$C_i^{(\pi)}$. The quantized weight is
\[
\widehat W_{i,j}^{(\pi)} = C_i^{(\pi)}\!\left[q_{i,j}^{(\pi)}\right],
\qquad \pi\in\{L,H\}.
\]

The low-precision index forms the $b_L$ most significant bits of the
corresponding $b_H$-bit higher-precision index, where $b_L<b_H$. Let $u_{i,j}$
denote the integer encoded by the remaining $b_H-b_L$ low-order bits. The
complete higher-precision index~is
\[
q_{i,j}^{(H)} = 2^{\,b_H-b_L}q_{i,j}^{(L)}+u_{i,j},
\quad u_{i,j}\in\{0,\ldots,2^{\,b_H-b_L}-1\}.
\]
To illustrate the equation above, consider the Q4-to-Q8 upgrade shown in
Figure~\ref{fig:nested-weight-representation}. The resident Q4 index is 10 and
the four refinement bits \texttt{0110} encode 6, so the reconstructed Q8 index
is $2^4 \cdot 10 + 6 = 166$.

APRO-MoE stores a low-precision base and a separate refinement package for
each expert on the SSD. The base contains the low-precision indices
$q_{i,j}^{(L)}$ and the corresponding row-wise codebooks $C_i^{(L)}$. The
runtime loads the base at initialization and keeps it in memory. The
refinement package contains the additional index bits $u_{i,j}$ and the
higher-precision codebooks $C_i^{(H)}$. To upgrade an expert, the runtime
reads only its refinement package and appends the additional bits to the
resident indices to reconstruct the higher-precision indices.

After reserving memory for resident weights and runtime state, the system
uses the actual size of a complete higher-precision representation to
determine how many experts each layer can retain at higher precision. When
an expert returns to low precision, the runtime releases its higher-precision
representation, freeing the space for another expert.

\FloatBarrier
\subsection{Expert Demand Estimation}
\label{sec:demand-estimation}

APRO-MoE uses routing history to predict expert demand in subsequent
inference steps. The \textbf{gate-mass share} is the fraction of the total
gating weight in a layer that an expert receives. It guides the selection of
experts to keep at higher precision. The \textbf{invocation share} is the
fraction of all calls to routed experts in the layer that go to that expert.
Within the higher-precision expert set, experts with larger estimated
invocation shares have priority for GPU execution.

\paragraph{Routing observations}
Let $t$ denote the cumulative number of tokens processed across all requests.
For each token, the router selects $K_\ell$ distinct experts from the
$E_\ell$ routed experts in layer $\ell$. Let $g_{t,\ell,k}$ denote the
normalized gating weight assigned to expert $k$ for token $t$, with
$g_{t,\ell,k}=0$ for an unselected expert. Let $z_{t,\ell,k}$ equal $1$ if
the router selects expert $k$ for token $t$ in layer $\ell$, and $0$
otherwise. These statistics cover routed experts and exclude shared experts.

\paragraph{Exponentially decayed routing histories}
As inference progresses, the router may begin to favor different experts.
If all tokens receive equal weight, a demand estimate based on a long routing
history may understate the impact of recent routing changes. APRO-MoE
therefore gives recent observations more weight. When processing token $t$,
it weights the observations from each past token $s$ by $\gamma^{t-s}$,
where $\gamma=2^{-1/H}$ and $H>0$ is the half-life in
tokens~\cite{xue2024moe,holt2004forecasting}.

To apply this weighting online, the runtime maintains a gate-mass history
$D^{(1)}_{t,\ell,k}$ and an invocation history $D^{(2)}_{t,\ell,k}$ for
each expert $k$ in layer $\ell$. Starting from
$D^{(1)}_{0,\ell,k}=D^{(2)}_{0,\ell,k}=0$, it updates both histories for
each token as follows.
\[
\begin{aligned}
D^{(1)}_{t,\ell,k}
&=\gamma D^{(1)}_{t-1,\ell,k}+g_{t,\ell,k},\\
D^{(2)}_{t,\ell,k}
&=\gamma D^{(2)}_{t-1,\ell,k}+\frac{z_{t,\ell,k}}{K_\ell}.
\end{aligned}
\]

\paragraph{Batched updates}
The runtime accumulates observations from prefilling and decoding in global
token order and retains the histories across request boundaries and expert
configuration changes. A forward pass during prefilling typically processes
multiple tokens at once, so the runtime can combine their per-token updates
into a single update for the batch.

\begin{samepage}
For a batch of $\Delta t=t-t'$ tokens with global
indices \({t'+1,\ldots,t}\), the equivalent batched updates are
\[
\begin{aligned}
D^{(1)}_{t,\ell,k}
&=\gamma^{\Delta t}D^{(1)}_{t',\ell,k}
+\sum_{s=t'+1}^{t}\gamma^{t-s}g_{s,\ell,k},\\
D^{(2)}_{t,\ell,k}
&=\gamma^{\Delta t}D^{(2)}_{t',\ell,k}
+\sum_{s=t'+1}^{t}\gamma^{t-s}\frac{z_{s,\ell,k}}{K_\ell}.
\end{aligned}
\]
\end{samepage}

\paragraph{Gate-mass and invocation shares}
For each token $s$ in layer~$\ell$, $\sum_{j=1}^{E_\ell}g_{s,\ell,j}=1$
and $\sum_{j=1}^{E_\ell}\frac{z_{s,\ell,j}}{K_\ell}=1$. Thus, at token
$t$, the layer total for either history is the sum of these unit
contributions, each weighted by $\gamma^{t-s}$.
\[
\sum_{j=1}^{E_\ell}D^{(1)}_{t,\ell,j}
=
\sum_{j=1}^{E_\ell}D^{(2)}_{t,\ell,j}
=
\sum_{s=1}^{t}\gamma^{t-s}.
\]

The runtime divides each accumulated value for expert $k$ by the
corresponding layer total to obtain the estimated gate-mass share
$p_{t,\ell,k}$ and invocation share $a_{t,\ell,k}$.
\[
p_{t,\ell,k}
=\frac{D^{(1)}_{t,\ell,k}}
       {\sum_{j=1}^{E_\ell}D^{(1)}_{t,\ell,j}},
\qquad
a_{t,\ell,k}
=\frac{D^{(2)}_{t,\ell,k}}
       {\sum_{j=1}^{E_\ell}D^{(2)}_{t,\ell,j}}.
\]

Section~\ref{sec:precision-updates} describes how APRO-MoE uses
$p_{t,\ell,k}$ to evaluate which experts to keep at higher precision and
$a_{t,\ell,k}$ to evaluate their placement on the CPU or GPU.

\subsection{Precision Updates and Expert Migration}
\label{sec:precision-updates}

{\color{black}
APRO-MoE uses the two routing estimates from Section~\ref{sec:demand-estimation}
to update expert precision and placement. As illustrated in Figure~\ref{fig:system-overview},
APRO-MoE uses gate-mass share to select experts for higher precision,
then uses invocation share to decide which of them to place on the GPU.

\paragraph{Selecting experts for higher precision}
Layer $\ell$ contains $E_\ell$ routed experts. The GPU executes $n_\ell^V$ of
them at higher precision (Hot), and the CPU executes $n_\ell^D$ at higher
precision (Warm). These counts remain fixed during inference. The remaining
experts (Cold) execute on the CPU using their resident low-precision weights.

At each check, APRO-MoE ranks the experts using the current routing history.
Let $t$ be the total number of tokens processed across all requests at the time
of the check. Selecting the $n_\ell^V+n_\ell^D$ experts with the largest
estimated gate-mass shares $p_{t,\ell,k}$ in layer $\ell$ gives the candidate
higher-precision set
\[
\mathcal H_\ell^\star
=
\operatorname{TopN}_{\,n_\ell^V+n_\ell^D}
\left(\{p_{t,\ell,k}\}_{k=1}^{E_\ell}\right).
\]

Here, $\operatorname{TopN}_m$ returns the IDs of the $m$ highest-scoring
experts.

To decide whether to replace the current higher-precision set $\mathcal H_\ell$
with the candidate $\mathcal H_\ell^\star$, APRO-MoE estimates how much
additional gating weight the candidate would cover in subsequent inference
steps. We define \textbf{higher-precision coverage} as the fraction of the total
gating weight in a layer assigned to experts that execute at higher precision.
APRO-MoE estimates this fraction for each set by summing the gate-mass shares
$p_{t,\ell,k}$ of its members.

In each layer, the runtime subtracts the estimated coverage of the current set
from that of the candidate. Averaging these differences over the $L$ layers
gives the expected coverage gain
\[
\rho_t^{(1)}
=
\frac{1}{L}\sum_{\ell=1}^{L}
\left(
\sum_{k\in\mathcal H_\ell^\star}p_{t,\ell,k}
-
\sum_{k\in\mathcal H_\ell}p_{t,\ell,k}
\right).
\]

If $\rho_t^{(1)}$ reaches the user-defined threshold $\theta_1\in(0,1]$, the
runtime adopts the candidate sets across all layers. Otherwise, it retains the
current sets.

\paragraph{Placing higher-precision experts}
Once APRO-MoE selects the higher-precision set $\overline{\mathcal H}_\ell$
for the current round, it compares two placements. The baseline placement keeps
experts on their current devices wherever possible. Its Hot set is denoted by
$\mathcal V_\ell^{\mathrm{tmp}}$. The candidate Hot set $\mathcal V_\ell^\star$
consists of the $n_\ell^V$ experts in $\overline{\mathcal H}_\ell$ expected
to receive the most calls. APRO-MoE compares the fraction of expert calls the
GPU would handle under each placement.

Let $\mathcal V_\ell$ denote the set of Hot experts in the current
higher-precision set $\mathcal H_\ell$. In the baseline placement, current Hot
experts that remain in $\overline{\mathcal H}_\ell$ stay on the GPU. Those
that leave the higher-precision set free
$m_\ell=|\mathcal V_\ell\setminus\overline{\mathcal H}_\ell|$ GPU slots.
The runtime fills these slots by selecting newly admitted experts in descending
order of gate-mass share. This gives the baseline Hot set
\[
\mathcal V_\ell^{\mathrm{tmp}}
=
\bigl(\mathcal V_\ell\cap\overline{\mathcal H}_\ell\bigr)
\;\cup\;
\operatorname{TopN}_{m_\ell}
\left(\{p_{t,\ell,k}\}_{k\in\overline{\mathcal H}_\ell\setminus\mathcal H_\ell}\right).
\]

The remaining experts in $\overline{\mathcal H}_\ell$ are assigned to the CPU.
If the higher-precision set stays the same, $m_\ell=0$ and the baseline Hot set
equals the current Hot set $\mathcal V_\ell$.

For the candidate placement, APRO-MoE keeps $\overline{\mathcal H}_\ell$ fixed
and selects the $n_\ell^V$ experts with the largest estimated invocation shares
$a_{t,\ell,k}$. The candidate Hot set is
\[
\mathcal V_\ell^\star
=
\operatorname{TopN}_{\,n_\ell^V}
\left(\{a_{t,\ell,k}\}_{k\in\overline{\mathcal H}_\ell}\right).
\]

We define \textbf{GPU invocation coverage} as the fraction of all routed expert
calls in a layer that execute on the GPU. Each invocation share $a_{t,\ell,k}$
from Section~\ref{sec:demand-estimation} estimates the fraction of those calls
that go to expert $k$. Summing these shares over a Hot set therefore estimates
its GPU invocation coverage in subsequent inference steps.

The runtime computes the expected coverage gain in each layer by subtracting
the estimated coverage of the baseline Hot set from that of the candidate.
Averaging these gains over the $L$ layers gives
\[
\rho_t^{(2)}
=
\frac{1}{L}\sum_{\ell=1}^{L}
\left(
\sum_{k\in\mathcal V_\ell^\star}a_{t,\ell,k}
-
\sum_{k\in\mathcal V_\ell^{\mathrm{tmp}}}a_{t,\ell,k}
\right).
\]

The runtime uses the baseline placement by default and adopts the candidate
placement across all layers if the expected coverage gain $\rho_t^{(2)}$
reaches the user-defined threshold $\theta_2\in(0,1]$.

\paragraph{Configuration check schedule}
For a single request, the runtime checks the higher-precision expert set between
consecutive prefill chunks. During decoding, each request triggers a check of
the higher-precision expert set every $N$ output tokens, where $N$ is
configurable. At each of these checks, the runtime applies only the
\textbf{precision criterion}. It adopts the candidate sets if the expected gain
in higher-precision coverage satisfies $\rho_t^{(1)}\ge\theta_1$. When the
request completes normally, the runtime applies the precision criterion once
more, then evaluates GPU placement even if it retains the current
higher-precision set. It adopts the candidate placement if the expected gain
in GPU invocation coverage satisfies the \textbf{placement criterion},
$\rho_t^{(2)}\ge\theta_2$.

When requests run concurrently, they share the routing history and expert
configuration. Once all forward passes using the current configuration have
finished, the runtime combines pending checks into one round and evaluates the
precision criterion once. If any pending check was triggered by normal request
completion, the runtime also evaluates the placement criterion once using the
same routing statistics.

\paragraph{Weight preparation and migration}
After selecting the final configuration, APRO-MoE prepares or moves weights
only for experts whose precision or device assignment changes. To upgrade a
Cold expert, the runtime reads only its refinement package (as defined in
Section~\ref{sec:expert-representation}) from the SSD. It combines the package
with the resident low-precision base to recover the higher-precision
representation. When an expert moves between Hot and Warm, the runtime
transfers its existing higher-precision representation between CPU and GPU
memory. When an expert becomes Cold, the runtime releases that representation
and resumes using its resident low-precision weights.

Once the required weights are ready and all outstanding accesses to the storage
being replaced have finished, the runtime atomically commits the new precision
and device assignments. The new configuration is then adopted for subsequent
forward passes.
}

\subsection{Quantized Expert Kernels}
\label{sec:expert-execution}

APRO-MoE's nested representation encodes expert weights as indices into
row-wise codebooks. The kernels must look up the corresponding weight
values before multiplying them by activations. Reconstructing an entire
projection before computation requires writing the full BF16 projection
to a temporary buffer and reading it back for multiplication. To reduce
this overhead during serving, APRO-MoE's CPU and GPU kernels reconstruct
weights at a granularity suited to each execution path,
as shown on the right side of Figure~\ref{fig:system-overview}. Under the committed expert
configuration, the two branches can run concurrently, and the runtime
merges their gating-weighted outputs after both finish.

\paragraph{CPU expert kernels}
The CPU kernels use the resident low-precision base or the prepared
higher-precision representation, depending on the expert assignment.
Inside the AVX-512 dot-product loop, they reconstruct short BF16 weight
vectors and accumulate products in FP32. When an expert processes
multiple tokens, each reconstructed vector serves an entire token block.
This amortizes the lookup across tokens and limits temporary weight
storage to short vectors. To expose more parallelism when only a few
experts receive a single token each, the runtime splits eligible tasks
across output rows. It also divides large token groups into chunks.

\paragraph{GPU kernel selection}
The dispatcher selects a kernel based on the number of tokens in a
segment and the configured number of GPU expert slots. For short
segments, fused lookup reconstructs weights within the
multiply--accumulate loop, avoiding the cost of expanding an entire
projection for a small number of tokens. For larger segments with a
supported slot count, temporary expansion reconstructs one projection
at a time into a reusable BF16 buffer and uses tiled GEMM. The expanded
weights are shared across the segment's tokens, amortizing
reconstruction. Fused lookup also serves as the fallback when temporary
expansion is unavailable.

\FloatBarrier
\begingroup
\color{black}
\section{Evaluation}
\label{sec:evaluation}

\begingroup
\color{black}
\subsection{Experimental Setup}
\label{sec:experimental-setup}

\paragraph{Platform}
We conduct experiments using a single NUMA node with one 64-core AMD EPYC
9555 CPU, one NVIDIA RTX 6000D GPU with 84 GB of GDDR7 memory, and 256 GB
of DDR5-5600 host memory, from which we allocate experiment-specific
host-memory budgets while separately limiting GPU memory. A single 4 TB
Samsung 9100 PRO PCIe Gen5 $\times$4 NVMe SSD serves as the backing storage
for expert-weight offloading, with a rated sequential read bandwidth of up
to 14.8 GB/s and random-read performance of up to 2.2 million IOPS.

\paragraph{Models}
We evaluate Qwen3.5-122B and Qwen3.5-397B~\cite{qwen35122card2026,qwen35397card2026},
which have 48 and 60 MoE layers with 256 and 512 routed experts per layer,
selecting 8 and 10 experts per token, respectively. Both models also
activate one shared expert per MoE layer. We retain the native precision
(BF16/F32) of weights outside the routed experts, except for llama.cpp and Colibri,
which use Q8/F32 weights. Routed expert weights use Q8 by default across
all systems. APRO-MoE leaves Cold experts' refinement packages on SSD,
retaining their Q4 bases in CPU DRAM for low-precision execution and
reconstruction of Q8 representations.

\paragraph{Baselines}
We compare APRO-MoE with four representative SSD-backed MoE inference
systems spanning two categories: OS-managed demand paging and
expert-level offloading. llama.cpp~\cite{llamacpp2026} represents OS-managed
demand paging: it memory-maps GGUF weights and relies on the Linux page
cache to serve CPU-side weight accesses, fetching missing pages from SSD.
We retain its native CUDA backend and weight-loading paths and use its
native batching for concurrent requests.
FlashMoE~\cite{kim2026flashmoe} represents expert-level offloading with
asynchronous expert loading and GPU execution. To our knowledge, its
source code was unavailable at the time of our experiments, so we
reimplemented its asynchronous loading and GPU execution paths. Because
the implementation and trained model for its learned cache replacement
policy were unavailable, we evaluate two variants, FlashMoE-LRU and
FlashMoE-LFU. Both fetch the complete weights of an expert from SSD on a
cache miss and use identical execution paths, I/O paths, and cache
capacity in each setting. Strata~\cite{strata2026} and Colibri~\cite{colibri2026}
combine expert caching and prefetching across GPU memory, host memory,
and SSD storage with CPU--GPU execution. We adapt the open-source Strata
engine to both Qwen3.5 models using GGML Q8 operators, preserving its
three execution paths and CUDA Graphs for decoding. Following Strata's
default configuration, we leave residency bias disabled because enabling
it can change which experts the router selects. For Colibri, we adapt
the model interface and retain its native CPU and CUDA execution paths.
We enable predictive prefetching and retain Colibri's default setting of
disabled cache-aware expert selection. Concurrent requests share one model and expert cache, with
separate sequence state for each request.

\par
\endgroup

\subsection{End-to-End Efficiency Performance}
\label{sec:end-to-end-performance}

\begingroup
\color{black}
We construct prompts from
LongBench~\cite{bai2024longbench} and generate 512 output tokens per
request. The input-length experiments use 128, 256, 512, and 1024 input
tokens with one concurrent request. The concurrency experiments fix the
input length at 512 tokens and vary the number of concurrent requests
over $C\in\{1,4,8,16\}$. We report inference performance together with
the SSD reads incurred by serving these requests.

For experiments with Qwen3.5-122B, we limit GPU memory to 32\,GiB and host memory to
70\,GiB for the input-length experiments and 76\,GiB for the concurrency
experiments. For Qwen3.5-397B, we use approximately 84\,GiB of GPU memory,
with host-memory budgets of 224\,GiB and approximately 252\,GiB,
respectively. All systems use the same resource budgets within each model
and experiment group.
{\color{black}Resource budgets and cache configurations differ
between the two groups, so the 512-token input-length results and the
$C=1$ concurrency results are not interchangeable.}

\begin{figure*}[!t]
\color{black}
\centering
\includegraphics[width=\textwidth]{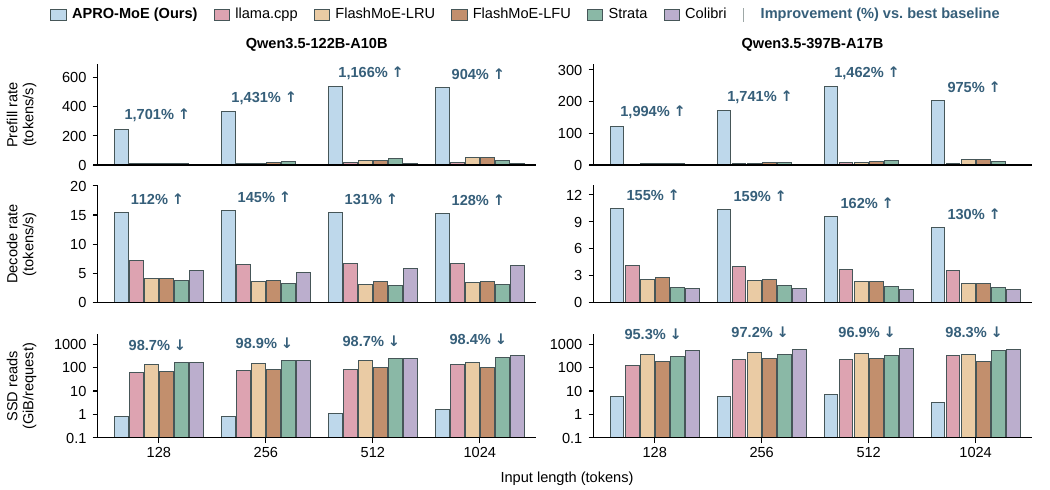}
\caption{\textbf{Single-request performance across input lengths.}
Each request generates 512 output tokens. The top two rows show
request-level prefill throughput and decode rate, respectively
(tokens/s, higher is better). The bottom row shows physical SSD reads
measured in separate runs (GiB/request, lower is better).
Percentages above each group show APRO-MoE’s gain in token rate ($\uparrow$)
or reduction in SSD reads ($\downarrow$) relative to the best baseline for
that metric and setting.}
\label{fig:performance-input-lengths}
\end{figure*}

For both models, APRO-MoE uses a routing-history half-life of
$H=8{,}192$ logical tokens in the end-to-end experiments. We set the
coverage-gain thresholds for higher-precision expert selection and Hot
placement to $\theta_1=\theta_2=0.015$. Each run starts with the
initial expert placement for its memory budget and an empty routing
history. After warm-up, the measured requests inherit the expert cache
and routing history from the same run.
\par
\endgroup

\begingroup
\color{black}
\subsubsection{Performance across Input Lengths}

APRO-MoE achieves the highest request-level prefill throughput at every
tested input length on both models (Figure~\ref{fig:performance-input-lengths}).
Its throughput is $10.04$--$18.01\times$ that of the fastest baseline at
each length on Qwen3.5-122B and $10.75$--$20.94\times$ on Qwen3.5-397B.
At 512 input tokens, APRO-MoE reaches 537.465 and 246.277 tokens/s on
the two models, respectively, compared with 42.446 and 15.771 tokens/s
for Strata, the fastest prefill baseline at this length.
APRO-MoE also achieves the highest single-request decode rate at every
tested input length. Its decode rate is $2.12$--$2.45\times$ that of
llama.cpp on Qwen3.5-122B and $2.30$--$2.62\times$ on Qwen3.5-397B.
llama.cpp is the fastest decode baseline at all four lengths on both models.

On Qwen3.5-122B, APRO-MoE reads 0.825--1.570\,GiB per request. Even the
baseline with the fewest SSD reads at each input length reads
$63.08$--$88.31\times$ as much data as APRO-MoE.
{\color{black} On Qwen3.5-397B, APRO-MoE reads 3.254--6.992\,GiB per request across the
four input lengths. The baseline with the lowest SSD traffic at
each input length reads $21.13$--$58.13\times$ as much data per request as APRO-MoE.}
These physical-read
measurements cover complete requests, exclude initial model loading and
warm-up, and are collected separately from performance measurements.
The reduction is consistent with APRO-MoE's use of resident Q4 bases for
Cold-expert execution and refinement-only reads for reconstruction of
Q8 representations.
\par
\endgroup

\begingroup
\color{black}
\subsubsection{Performance across Concurrency Levels}

\begin{figure*}[!t]
\color{black}
\centering
\includegraphics[width=\textwidth]{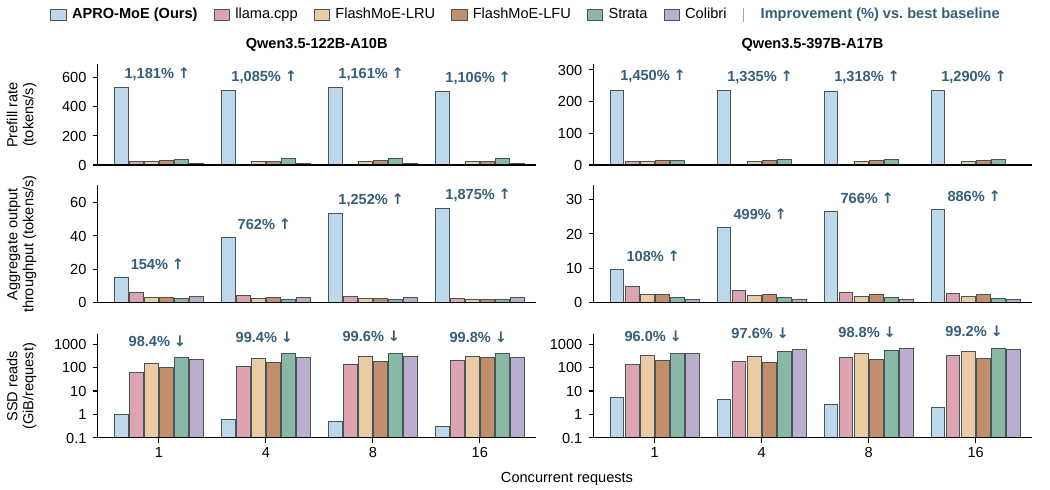}
\caption{\textbf{End-to-end performance across concurrency levels.}
Each request has 512 input tokens and generates 512 output tokens.
The top two rows show request-level prefill throughput and aggregate
output throughput, respectively (tokens/s, higher is better).
Aggregate output throughput includes time spent on prefill.
The bottom row shows physical SSD reads measured in separate runs
(GiB/request, lower is better).
Percentages above each group show APRO-MoE’s gain in token rate ($\uparrow$)
or reduction in SSD reads ($\downarrow$) relative to the best baseline for
that metric and setting.}
\label{fig:performance-concurrency}
\end{figure*}

As concurrency increases from 1 to 16, APRO-MoE's aggregate output
throughput rises from 14.905 to 56.613 tokens/s on Qwen3.5-122B and from
9.714 to 27.127 tokens/s on Qwen3.5-397B, yielding $3.80\times$ and
$2.79\times$ increases, respectively (Figure~\ref{fig:performance-concurrency}).
Every baseline with measurements at both endpoints delivers lower aggregate
throughput at concurrency 16 than at concurrency 1. At 16 concurrent
requests, APRO-MoE delivers $19.75\times$ the aggregate output throughput
of Colibri on Qwen3.5-122B and $9.86\times$ that of llama.cpp on
Qwen3.5-397B, the fastest measured baselines for the respective models.
APRO-MoE's request-level prefill throughput remains stable across concurrency
levels. At concurrency 16, it delivers $12.06\times$ and $13.90\times$ the
prefill throughput of Strata on Qwen3.5-122B and Qwen3.5-397B, respectively.
Strata is the fastest prefill baseline on both models at this concurrency.
Aggregate output throughput includes prefill and all execution time within
the measurement batch.

APRO-MoE's SSD reads per request decrease as concurrency increases on
Qwen3.5-122B, falling from 1.013\,GiB at one concurrent request to
0.320\,GiB at 16 concurrent requests. In contrast, every baseline reads
more per request at concurrency 16 than at concurrency 1. At concurrency 16,
llama.cpp has the fewest SSD reads among the baselines on Qwen3.5-122B,
yet it reads 207.983\,GiB per request, approximately $650\times$ as much
as APRO-MoE.
{\color{black}On Qwen3.5-397B, APRO-MoE’s SSD reads per request
fall from 5.394 to 2.010 GiB as concurrency increases from 1 to 16. }
{\color{black}On both models, this decline in SSD reads per request is
consistent with amortizing refinement reads across concurrent requests.}
\par
\endgroup

\begingroup
\color{black}
\subsection{Model Quality under Precision Offloading}
\label{sec:model-quality}

We evaluate model quality on Qwen3.5-122B using
MMLU~\cite{hendrycks2021mmlu} and HellaSwag~\cite{zellers2019hellaswag},
covering knowledge and commonsense reasoning.
We evaluate all 14,042 MMLU test questions with 5-shot accuracy
and a fixed stratified subset of 1,500 HellaSwag validation questions
with 0-shot normalized accuracy.
Each configuration is evaluated once on the same questions
in the same fixed order, with routing history carried across questions. This
experiment uses Q4 high-precision and Q2 low-precision expert
representations to amplify the impact of precision reduction and better
assess APRO-MoE's effectiveness in preserving model quality. We compare
APRO-MoE with uniform Q4, uniform Q2, and fixed initial residency.
Following the policy defined in Section~\ref{sec:precision-updates}, we jointly vary the
coverage-gain thresholds for precision allocation and Hot-expert
placement, setting
$\theta_1=\theta_2=\theta\in\{0.015,0.05,0.1,0.5\}$.
The dynamic and fixed-residency configurations share the same capacity
budgets and initial placement, and start with empty routing histories.
Fixed residency ($\theta=\infty$) retains routing and history tracking
but disables configuration updates and migration.
Table~\ref{tab:model-quality} reports the results.

At $\theta=0.015$, APRO-MoE maintains near-Q4 quality on both tasks:
it achieves 87.43\% on MMLU, 0.28 percentage points below uniform Q4,
and 86.33\% on HellaSwag, only two fewer correct answers than uniform Q4.
Both scores exceed those of uniform Q2.
Compared with fixed initial residency, APRO-MoE improves
MMLU and HellaSwag by 1.05 and 1.47 percentage points, respectively,
demonstrating the benefit of adapting precision allocation.
Increasing $\theta$ raises the coverage gain
required to accept an update, making the policy more conservative. As
$\theta$ increases from 0.015 to 0.5, MMLU accuracy decreases from
87.43\% to 86.38\%, while HellaSwag fluctuates slightly at smaller
thresholds before falling to 84.87\%.
At $\theta=0.5$, both aggregate scores match fixed residency. These results indicate
that a lower update threshold helps preserve quality on MMLU and
HellaSwag.

\begin{table*}[t]
\color{black}
\centering
\caption{Model quality under precision offloading on Qwen3.5-122B.
APRO-MoE with different update thresholds $\theta$ and fixed residency
use Q2/Q4 expert representations.
Scores are percentages (higher is better).
Bold marks column maxima; underlining marks the best APRO-MoE scores,
including ties.
$\theta=\infty$ denotes explicitly frozen initial residency.}
\label{tab:model-quality}
\small
\setlength{\tabcolsep}{6pt}
\renewcommand{\arraystretch}{1.12}
\begin{tabular*}{\textwidth}{@{\extracolsep{\fill}}lrr@{}}
\hline
Configuration & MMLU & HellaSwag \\
\hline
Uniform Q4 & \textbf{87.72} & \textbf{86.47} \\
Uniform Q2 & 84.24 & 81.27 \\
\hline
APRO-MoE ($\theta=0.015$) & \underline{87.43} & \underline{86.33} \\
APRO-MoE ($\theta=0.05$) & 87.38 & 86.13 \\
APRO-MoE ($\theta=0.1$) & 86.93 & \underline{86.33} \\
APRO-MoE ($\theta=0.5$) & 86.38 & 84.87 \\
\hline
Fixed initial residency ($\theta=\infty$) & 86.38 & 84.87 \\
\hline
\end{tabular*}
\end{table*}

\par
\endgroup
\color{black}
\subsection{I/O Benefits of Nested Representation}
\label{sec:nested-io-benefits}

We evaluate whether reusing resident low-precision bases reduces the
SSD reads needed to restore higher-precision experts. We compare
APRO-MoE's nested representation (Nested), which loads refinement
packages to reconstruct Q8 from resident Q4 bases, with an independent
representation (Independent), which loads complete Q8 weights stored
separately from Q4. We losslessly export Independent's Q8 weights from
Nested and verify matching operator outputs on both the CPU and GPU.
Both variants use the same execution kernels, initial expert sets, and
Hot/Warm capacities. We use Qwen3.5-122B with a 32\,GiB GPU-memory limit
and the input-length and concurrency workloads from
Section~\ref{sec:end-to-end-performance}.
Nested and Independent have host-memory budgets of 70 and 80\,GiB for
the length sweep, and 76 and 88\,GiB for the concurrency sweep,
respectively. The extra host memory can affect caching, and policy
updates evolve independently in each run. Thus, the comparison holds
expert-cache capacities fixed but does not hold host-memory budgets or
update sequences fixed. Nested reduces the representation payload of
one expert upgrade from 11.5 to 7\,MiB, a 39.13\% reduction, by fetching
only the missing refinement package. It also reduces total expert-file
storage from 193.875 to 139.875\,GiB, a 27.85\% reduction.

Figure~\ref{fig:nested-io-benefits} shows that these representation
savings translate into lower physical SSD reads across all measured
conditions. Relative to Independent, Nested reduces reads per request
by 27.42--33.19\% across input lengths and 38.83--39.80\% across
concurrency levels. At 16 concurrent requests, reads fall from
0.5233 to 0.3201\,GiB per request. In the concurrency sweep, the
reduction in SSD reads per request is close to the 39.13\% reduction
in per-upgrade payload. By reusing the resident Q4 base, Nested fetches
only the refinement package to restore Q8 weights, reducing SSD reads
per request.

\begin{figure}[t]
\color{black}
\centering
\includegraphics[width=\columnwidth]{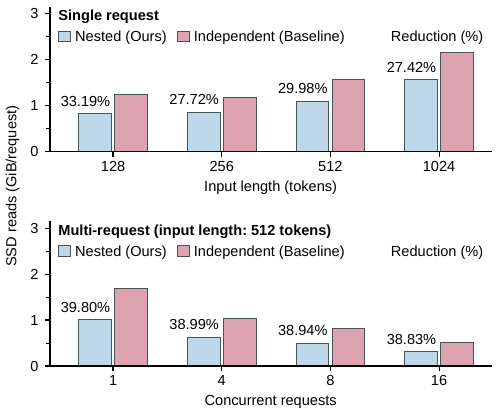}
\caption{\textbf{SSD reads with nested and independent representations on
Qwen3.5-122B.} Both sweeps generate 512 output tokens per request.
Labels show the percentage reduction from Independent to Nested.
Reads are physical weight-file reads per completed request, measured
in separate I/O runs, including request-end reads and excluding initial
loading and warm-up. Each condition uses one run.}
\label{fig:nested-io-benefits}
\end{figure}

\subsection{Efficiency of APRO-MoE's CPU Expert Kernels}
\label{sec:kernel-efficiency}

To assess the benefit of reconstructing weights during computation
(Section~\ref{sec:expert-execution}), we measure the latency and
working-set size of a single expert forward pass on the CPU.
For larger batches on GPUs, prior work uses an expand-then-compute strategy
for nested quantized weights~\cite{park2024any}, which we call
\mbox{AP-Expand}.
We implement AP-Expand on the CPU and compare it with our compact expert
kernels using identical quantized weights. Our CPU implementation
reconstructs full BF16 weight matrices with AVX-512 before invoking
ggml's BF16 kernels~\cite{ggml2026}.
Both paths compute the complete
expert forward pass, including gate, up, activation, and down, on one
pinned AMD EPYC 9555 CPU thread. We test six experts from Qwen3.5-122B
at Q2, Q4, and Q8 with $T_e\in\{1,16,128\}$ tokens per expert, using
a rotating pool of resident experts to simulate streaming weight access.
Timing excludes SSD reads and the rotation itself. Each condition uses
five rounds of ten warm-up and thirty timed calls.
Figure~\ref{fig:cpu-expert-kernels}(a) shows that APRO-MoE achieves
$1.59$--$2.55\times$ speedups across all nine conditions. At $T_e=1$,
Q4 and Q8 achieve $2.52\times$ and $2.55\times$ speedups, respectively;
at $T_e=128$, speedups remain $1.59$--$1.88\times$ across the three
precisions. These results show that compact execution outperforms the
expand-then-compute CPU reference across the tested token-group sizes.

\begin{figure}[t]
\color{black}
\centering
\includegraphics[width=\columnwidth]{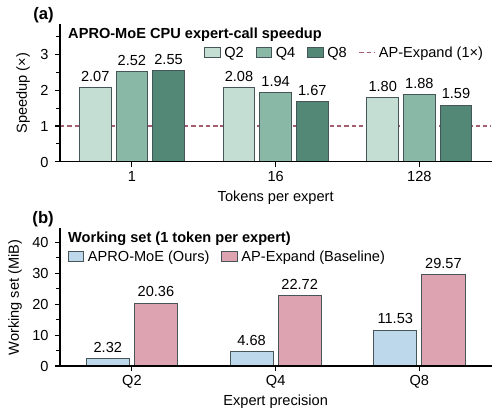}
\caption{\textbf{Efficiency of APRO-MoE's CPU expert kernels.} (a) Speedups over
full BF16 expansion followed by computation (AP-Expand); the dashed
line marks equal latency. Ratios are paired by expert and round,
geometrically averaged across six experts, and summarized by the median
over five rounds. (b) Per-expert working sets at one token, including
weights, activations, and temporary buffers. Both paths use identical
quantized weights and a single CPU thread.}
\label{fig:cpu-expert-kernels}
\end{figure}

The compact kernels also reduce the per-expert working set by avoiding
full BF16 weight materialization. AP-Expand retains a 6\,MiB BF16
buffer for each of the three projections, totaling 18\,MiB of temporary
weights. APRO-MoE instead reconstructs and consumes short weight vectors
within the computation, reusing them across tokens in a block without
retaining complete BF16 matrices. At $T_e=1$, the working sets for
Q2, Q4, and Q8 decrease from 20.36, 22.72, and 29.57\,MiB to 2.32,
4.68, and 11.53\,MiB, respectively, reductions of approximately
61--89\% (Figure~\ref{fig:cpu-expert-kernels}(b)). These figures count
simultaneously live data for one expert call, rather than total process
memory. Together, the latency and working-set results support compact
CPU execution for the resident expert representations used by APRO-MoE.

\par
\endgroup

\section{Related Work}

\begingroup

\noindent\color{black}%
\textbf{SSD-Backed Expert Offloading.}
When expert weights exceed GPU memory, systems such as Mixtral-Offloading
store experts in host DRAM and transfer them to the GPU on
demand~\cite{eliseev2023offloading}. Fiddler, KTransformers, and Wang et al.\
also use the CPU to execute experts resident in host memory, reducing the
need to transfer their weights across
PCIe~\cite{kamahori2025fiddler,ktransformers2025,wang2026achieving}.
These DRAM-based approaches still require the model weights to fit in the
combined capacity of DRAM and GPU memory. SSD-backed systems support larger
models by storing weights on SSD and loading them into memory on demand.
llama.cpp memory-maps model weights and relies on OS demand
paging~\cite{llamacpp2026}. FlashMoE loads experts asynchronously from SSD
and uses cache replacement to reduce repeated reads~\cite{kim2026flashmoe}.
Strata and Colibri combine expert caching and prefetching across storage
tiers, and SSD-LLaMA organizes weights into independently retrievable
expert records and coordinates their delivery with CPU--GPU
execution~\cite{strata2026,colibri2026,ssdllama2026}.
Caching reduces repeated reads, and prefetching can overlap reads with
computation. With expert-level offloading, a nonresident expert can execute
only after its weights are fetched from SSD. These reads can stall prefill
and concurrent decoding when a single forward pass activates more distinct
experts than the cache can hold. APRO-MoE keeps a low-precision base for every
routed expert in DRAM, allowing experts to execute from resident weights and
reserving SSD reads for precision upgrades. In our evaluation, APRO-MoE
improves prefill throughput, and its aggregate decode throughput rises with
request concurrency (Section~\ref{sec:end-to-end-performance}). Its model
quality remains close to the uniform high-precision reference on the
benchmarks reported in Section~\ref{sec:model-quality}.

\par\addvspace{\smallskipamount}
\noindent\textbf{Nested Representations and Adaptive Expert Precision.}
Any-Precision LLM represents several weight precisions through shared
index prefixes and separate codebooks, which APRO-MoE adopts for routed
expert weights~\cite{park2024any}. Existing systems use different signals
to decide which precision to execute. HOBBIT can serve selected cache
misses with lower-precision experts, SliceMoE uses gating scores to select
precision and caches weight slices, and D$^2$MoE trains a separate router
to choose expert bit widths at
runtime~\cite{hobbit2024,choi2025slicemoe,wang2025d2moe}. PagedMoE combines
on-demand refinement with fused CPU GEMV and evaluates batch-size-one
decoding, where a miss in its expert prefix cache can still put SSD reads
on the expert execution path~\cite{pagedmoe2026}. APRO-MoE guarantees a
resident, executable base for every routed expert, uses recent routing
history to update the higher-precision set and its CPU--GPU placement,
and reuses reconstructed weights across tokens in its expert kernels for
prefill and concurrent decoding.\par

\endgroup

\section{Conclusion}

APRO-MoE shows that every routed expert can remain ready to execute even when the full expert weights exceed the combined capacity of CPU and GPU memory. A resident low-precision base lets prefill and concurrent decoding activate many experts without waiting for SSD reads, while recent routing history guides which experts receive higher precision. At 16 concurrent requests, this design delivers $19.75\times$ and $9.86\times$ the aggregate output throughput of the fastest evaluated SSD offloading baseline on Qwen3.5-122B and Qwen3.5-397B, respectively. In separate quality measurements, refining only selected experts kept scores within 0.3 percentage points of uniform high precision on both MMLU and HellaSwag.

\bibliography{references}

\end{document}